\documentclass[10pt,twocolumn,letterpaper]{article}

\usepackage[pagenumbers]{cvpr}

\usepackage{cuted} 

\usepackage{currfile} 

\usepackage{caption} 
\usepackage{fvextra}
\usepackage{tcolorbox}
\tcbuselibrary{breakable}

\definecolor{cvprblue}{rgb}{0.21,0.49,0.74}
\usepackage[pagebackref,breaklinks,colorlinks,allcolors=cvprblue]{hyperref}
\usepackage{multirow}
\usepackage{cuted}

\title{GRIT: Geometry-Regularized In-Context Transfer \\of Character and Camera Motion}

\author{
Zeming Liu$^{1,2,3}$ \quad
Haoxue Wu$^{2}$ \quad
Jie Ma$^{2}$ \quad
Jun Liang$^{2}$ \quad
Chuhua Xian$^{1,\dagger}$ \quad
Shengfeng He$^{3,\dagger}$ \quad
Jing Li$^{2}$\\[4pt]
{\normalsize $^{1}$South China University of Technology \qquad $^{2}$Orange Team, Moku Lab, HUJING Digital Media \& Entertainment Group}\\
{\normalsize $^{3}$Singapore Management University}\\[2pt]
{\small $^{\dagger}$Corresponding authors}\\[3pt]
{\small Project Page: \url{https://orange-3dv-team.github.io/GRIT/}}
}

\begin{document}
\maketitle

\setlength{\stripsep}{-5mm}
\begin{strip}
\centering
\includegraphics[width=\textwidth]{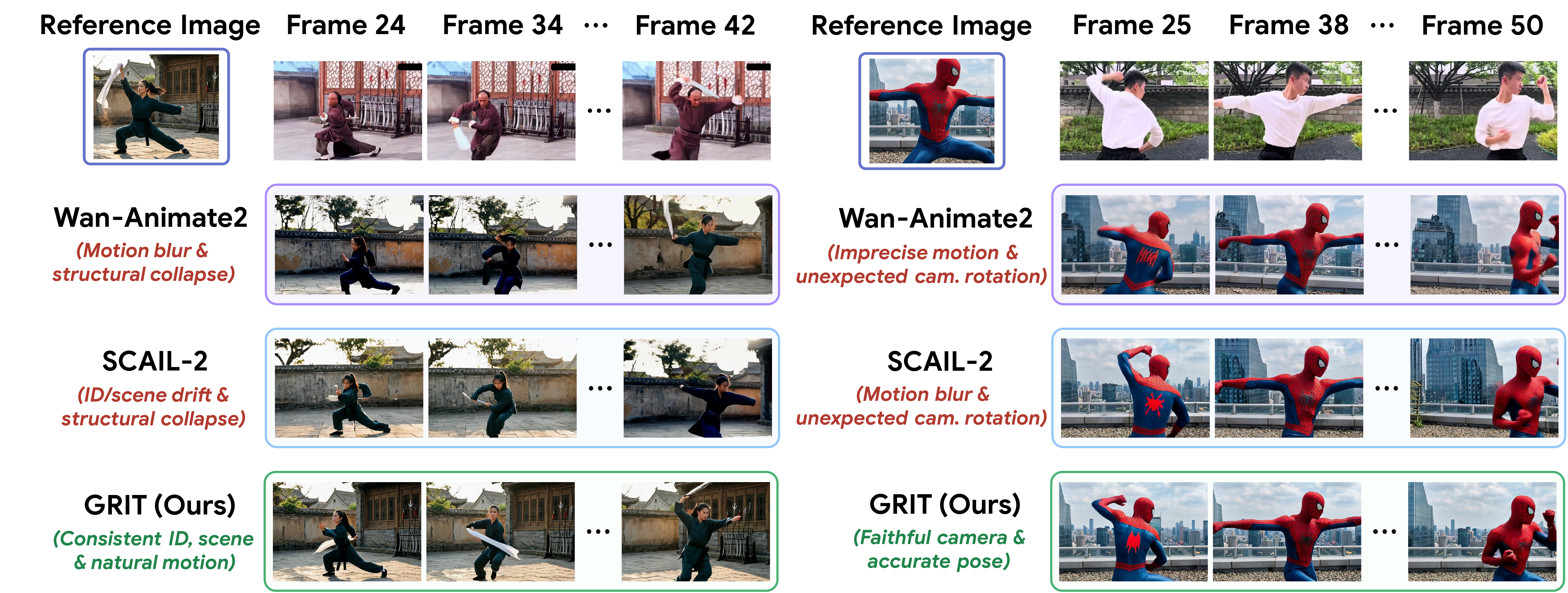}
\captionof{figure}{Without explicit geometric supervision, the state-of-the-art methods~\cite{wang2026wan,yan2026scail2} may confuse character motion with camera movement, leading to inaccurate actions or unintended viewpoint changes. In contrast, GRIT faithfully transfers both motion components while preserving the reference appearance.}\vspace{8mm}
\label{fig:teaser}
\end{strip}

\begin{abstract}
Video motion transfer requires preserving both character actions and camera movement, whose effects are inherently coupled in image space. Geometry-conditioned methods provide explicit motion constraints but depend on error-prone estimators at inference. In contrast, recent RGB-driven in-context methods avoid this dependency, yet their generation objectives lack explicit constraints to distinguish character motion from camera movement, often leading to inaccurate actions and camera drift.
To bridge this gap, we propose GRIT, a geometry-regularized framework that brings explicit geometric supervision into in-context motion transfer without requiring geometric conditioning at inference.
Our key idea is to regularize generative representations through lightweight readout heads that predict human poses and camera trajectories from intermediate diffusion features.
We first train these readouts on a frozen generative backbone, then freeze them to guide backbone optimization with complementary geometric objectives.
This encourages faithful character and camera motion transfer while retaining direct RGB-video conditioning at inference.
To support cross-identity training, we construct GRIT-Pairs through real-world reenactment, generative synthesis, and Unreal Engine rendering, and introduce GRIT-Bench to evaluate character and camera motion fidelity separately.
Extensive experiments show that GRIT improves motion fidelity and visual quality over existing methods.
\end{abstract}


\section{Introduction}
\label{sec:introduction}

Transferring human performance and camera movement to novel characters and scenes is an important task in video generation, with broad applications in film production and character animation. Given a reference image and a driving video, the goal is to reproduce the character actions and camera motion of the driving video while preserving the appearance of the reference image. However, character and camera motions are inherently coupled in image space: apparent subject displacement can arise from character movement, camera movement, or their combination. Consequently, visually plausible motion does not necessarily imply faithful motion transfer. Accurately preserving both character actions and camera dynamics, especially under complex movements, remains a fundamental challenge.

Existing approaches face a trade-off between explicit geometric control and direct visual conditioning. Geometry-conditioned methods extract intermediate representations, such as 2D skeletons, 3D meshes, or camera trajectories, to guide video generation~\cite{hu2024animate,zhang2024mimicmotion,zhu2024champ,yan2026scail}. Although these representations provide structured motion constraints, they depend on external estimators that are vulnerable to occlusion, motion blur, and rapid movements. Recent in-context methods~\cite{luo2026dreamactor,yan2026scail2,wang2026wan} avoid this dependency by conditioning generation directly on driving video latents, retaining richer visual motion cues. However, their generation objectives do not explicitly constrain the underlying character and camera dynamics. As shown in Fig.~\ref{fig:teaser}, the state-of-the-arts may reproduce plausible character movements while introducing unintended camera motion or viewpoint drift. This exposes a key limitation of existing in-context approaches: \emph{learning motion directly from videos does not necessarily guarantee its geometric fidelity.}

To bridge this gap, we propose \textbf{GRIT} (\textbf{G}eometry-\textbf{R}egularized \textbf{I}n-Context \textbf{T}ransfer), a framework that combines direct visual conditioning with explicit geometric supervision. Our key insight is that \emph{geometry need not serve as an inference-time condition; instead, it can regularize the internal representations of a generative model during training}. Specifically, we introduce lightweight readout heads that predict 2D human poses and camera trajectories from intermediate target-video features of a Diffusion Transformer (DiT). These two objectives provide complementary supervision: pose prediction constrains articulated character motion, while camera trajectory prediction constrains viewpoint changes. By jointly regularizing both aspects, GRIT encourages the backbone to preserve the geometric dynamics of the driving video rather than relying solely on visual motion patterns. As shown in Fig.~\ref{fig:teaser}, this enables GRIT to more faithfully reproduce both character actions and camera movements while maintaining the target appearance.

Effectively imposing geometric regularization, however, requires reliable geometric readouts. Jointly training randomly initialized readouts and the generative backbone may introduce unstable geometric gradients, weakening their ability to provide meaningful constraints. We therefore develop a two-stage \emph{readout-then-regularize} strategy. First, we freeze the backbone and train task-specific readouts to recover human poses and camera trajectories from multi-layer DiT features. We then freeze the learned readouts and fine-tune the backbone using their geometric prediction losses alongside the generation objective. By separating geometric readout learning from backbone regularization, this strategy establishes fixed geometric constraints that guide the generative representations toward greater motion fidelity. Importantly, the readouts are discarded at inference, allowing GRIT to retain direct RGB-driven generation without additional pose, camera, or segmentation inputs.

Beyond model design, learning faithful in-context motion transfer requires cross-identity video pairs that share character actions and camera dynamics while differing in appearance. Such pairs are scarce in the wild, and conventional self-reenactment does not provide the necessary cross-identity supervision. To address this challenge, we construct \textbf{GRIT-Pairs}, a dataset of 35,000 paired videos through three complementary sources. Real-world reenactment captures complex actions and natural camera dynamics; pose-driven synthesis expands character and scene diversity; and Unreal Engine (UE) rendering provides controllable action-camera configurations with accurate geometric annotations. Together, these sources balance motion realism, appearance diversity, and geometric controllability, providing a scalable foundation for joint character and camera motion transfer.

Finally, evaluating motion transfer requires distinguishing geometric fidelity from visual plausibility. Existing evaluations often emphasize perceptual quality or character motion, potentially overlooking errors in camera dynamics. We therefore introduce \textbf{GRIT-Bench}, a benchmark of 192 video pairs covering challenging actions and diverse camera movements. By separately evaluating character-motion accuracy, camera-trajectory fidelity, and visual quality, GRIT-Bench enables a more comprehensive assessment of joint motion transfer. Extensive experiments demonstrate that GRIT improves both geometric fidelity and perceptual quality over existing methods.

Our main contributions are summarized as follows:
\begin{itemize}
    \item We propose \textbf{GRIT}, a geometry-regularized in-context framework for joint character and camera motion transfer. Its two-stage readout-then-regularize strategy incorporates complementary pose and camera supervision into generative representations, improving geometric fidelity without requiring geometric conditioning or additional computation at inference.

    \item We construct \textbf{GRIT-Pairs}, a cross-identity dataset of 35,000 paired videos that combines real-world reenactment, generative synthesis, and controllable 3D rendering to support learning across diverse character appearances, complex actions, and camera dynamics.

    \item We introduce \textbf{GRIT-Bench}, a benchmark for systematically evaluating character and camera motion fidelity under challenging dynamics. Comprehensive experiments demonstrate the effectiveness of geometric regularization in improving motion accuracy and visual quality.
\end{itemize}

\begin{figure*}[t]
    \centering
    \includegraphics[width=.9\textwidth]{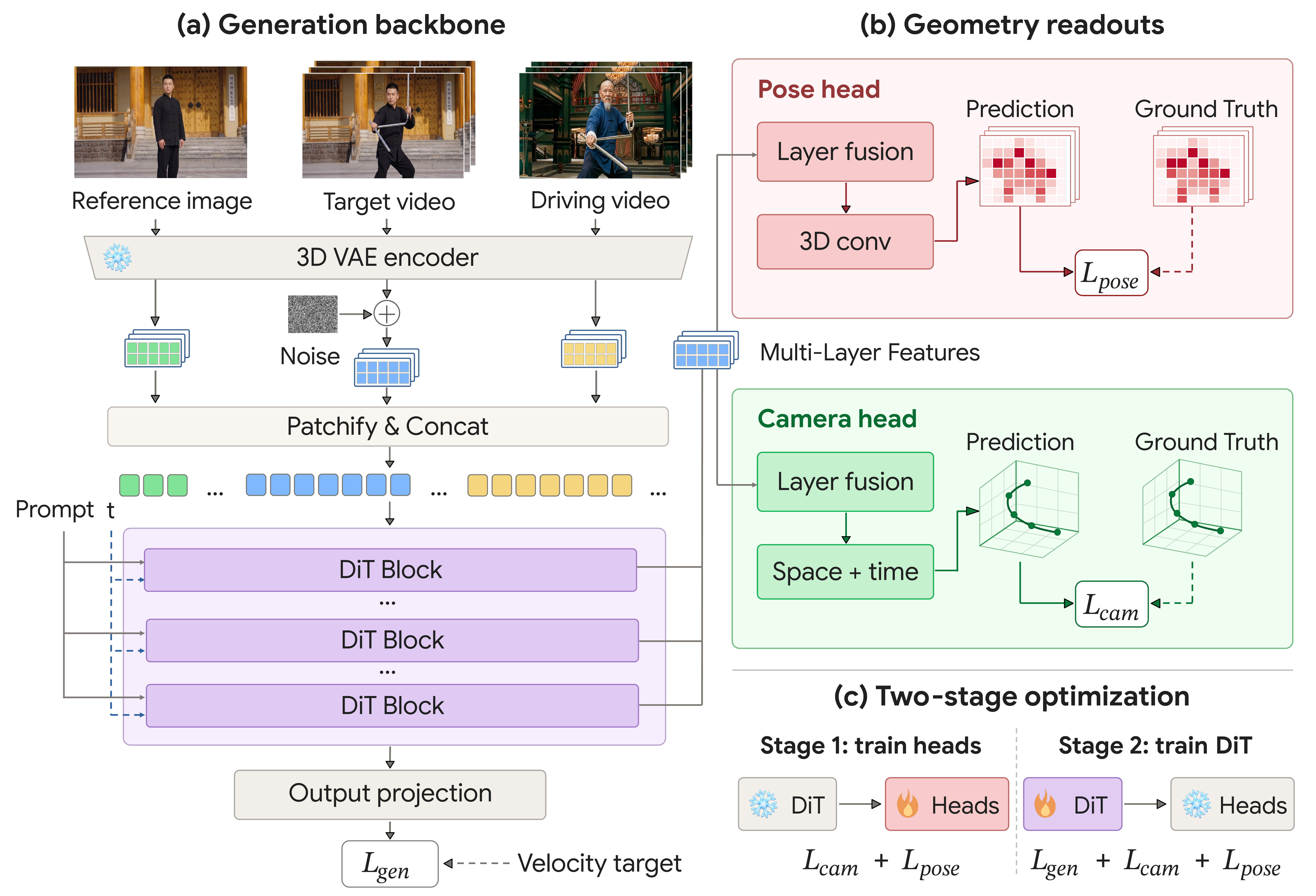}\vspace{-3mm}
    \caption{Overview of GRIT. Geometric readout heads predict human poses and camera trajectories from intermediate target-video features. The heads are trained first and then frozen to supervise the generation backbone.}\vspace{-5mm}
    \label{fig:GRIT-method}
\end{figure*}

\section{Related Work}
\label{sec:related-work}

\noindent\textbf{Human Motion Control and Transfer.}
Pose-based methods guide character animation using 2D skeletons or 3D body models~\cite{hu2024animate,zhu2024champ,zhang2024mimicmotion}, but depend on external estimators and may lose motion details. Implicit methods instead learn motion representations from videos. IM-Animation extracts motion tokens with joint-level supervision~\cite{xu2026animation}, while DreamActor-M2 and SCAIL-2 integrate driving videos directly into generative backbones through in-context conditioning~\cite{luo2026dreamactor,yan2026scail2}. Although these approaches avoid explicit pose estimation at inference, they primarily focus on character actions without explicitly supervising camera dynamics. GRIT introduces joint pose and camera supervision to improve geometric fidelity in video-driven motion transfer.

\par\noindent\textbf{Camera Motion and Joint Control.}
Camera-controlled generation typically conditions on explicit camera representations~\cite{wang2024motionctrl,he2024cameractrl,bahmani2025vd3d,bahmani2025ac3d}. MotionCtrl separates object and camera motion~\cite{wang2024motionctrl}, while CameraCtrl uses pixel-wise Pl\"ucker rays~\cite{he2024cameractrl}. CamCloneMaster instead learns camera motion transfer from paired videos with shared trajectories~\cite{luo2025camclonemaster}. For joint character and camera control, Uni3C uses point clouds and SMPL-X meshes~\cite{cao2025uni3c}, while ActCam constructs pose and depth guidance for target viewpoints~\cite{el2026actcam}. Unlike methods requiring geometric conditions at inference, GRIT transfers both motion components directly from RGB videos.

\par\noindent\textbf{Geometry-Assisted Generative Learning.}
Geometric supervision can improve the structural consistency of video generation. Track4Gen supervises diffusion features with point trajectories~\cite{jeong2025track4gen}, Structural Video Diffusion jointly predicts RGB, depth, and normals~\cite{wang2025multi}, and Geometry Forcing aligns generative features with pretrained 3D representations~\cite{wu2026geometry}. PosePilot incorporates depth and camera constraints~\cite{jin2025posepilot}, while CamGeo uses geometric distillation to improve camera-controlled generation~\cite{liu2026camgeo}. Building on geometry-assisted learning, GRIT uses training-time pose and camera readouts to regularize in-context motion transfer without additional inference-time conditions.

\section{GRIT}
\label{sec:method}

\subsection{In-Context Motion Transfer}
\label{sec:baseline}

Following recent video Diffusion Transformers~\cite{peebles2023scalable,yang2025Cogvideox,kong2024hunyuanvideo,wan2025wan}, we build our backbone upon Wan2.1~\cite{wan2025wan} with in-context conditioning~\cite{luo2026dreamactor,yan2026scail2}, as illustrated in Fig.~\ref{fig:GRIT-method}. Given a reference image $I_{\mathrm{ref}}$ specifying the target character and scene appearance, a driving video $V_{\mathrm{drive}}$ providing character and camera motion, and a text prompt $c_{\mathrm{text}}$, the model directly generates the target video $V_{\mathrm{out}}$ without auxiliary geometric or segmentation inputs.

Specifically, $I_{\mathrm{ref}}$, $V_{\mathrm{drive}}$, and $V_{\mathrm{out}}$ are encoded into VAE latents. Let $z_0$ denote the clean target-video latent. During training, we sample noise $\epsilon\sim\mathcal{N}(0,I)$ and timestep $\tau\in[0,1]$ to construct the noisy latent along a linear flow-matching path~\cite{lipman2023flow}:
\begin{equation}
    z_{\tau}=(1-\tau)z_0+\tau\epsilon,
    \label{eq:flow-path}
\end{equation}
where $\tau=0$ corresponds to the clean latent. Patchifying the reference, driving, and noisy target latents yields token sequences $Z_{\mathrm{ref}}$, $Z_{\mathrm{drive}}$, and $Z_{\mathrm{tar}}^{\tau}$, which are concatenated along the sequence dimension:
\begin{equation}
    Z_{\tau} = \operatorname{Concat}
    \bigl(Z_{\mathrm{ref}},Z_{\mathrm{drive}},Z_{\mathrm{tar}}^{\tau}\bigr).
    \label{eq:token-concat}
\end{equation}
The DiT backbone models joint spatiotemporal interactions across the concatenated sequence and predicts the velocity field of the target video. The backbone is optimized with the flow-matching objective:
\begin{equation}
    \mathcal{L}_{\mathrm{gen}}(\theta)
    = \mathbb{E}_{z_0,\epsilon,\tau,c}
    \bigl[\|v_{\theta}(z_{\tau},\tau,c)-(\epsilon-z_0)\|_2^2\bigr],
    \label{eq:gen-loss}
\end{equation}
where $\theta$ denotes the DiT parameters and $c=(Z_{\mathrm{ref}},Z_{\mathrm{drive}},c_{\mathrm{text}})$ summarizes the in-context visual and text conditions.

\subsection{Multi-Layer Geometric Readouts}
\label{sec:feature-supervision}
Prior works~\cite{xiong2026physalign,xu2026next} show that DiT backbones encode hierarchical representations. Shallower layers capture global spatial structure, while deeper layers refine fine-grained local details. Aggregating features across depths also allows geometric gradients to regularize multiple backbone levels rather than a single layer~\cite{xu2026next}. Furthermore, human pose relies on local joint details, whereas camera trajectory depends on global scene motion. We therefore perform task-specific multi-layer fusion for each readout branch.

Specifically, we extract target-video tokens from a set of intermediate DiT layers $\mathcal{S}$ spanning shallow-to-deep depths. Each layer's tokens are reshaped into a spatiotemporal feature grid $\mathcal{H}_{\mathrm{tar}}^\ell\in\mathbb{R}^{K\times H\times W\times D}$, where $K$ and $(H,W)$ denote the latent temporal and spatial dimensions, and $D$ is the hidden dimension. For each branch $m\in\{P,C\}$ (denoting pose and camera, respectively), we project $\mathcal{H}_{\mathrm{tar}}^\ell$ from $D$ to $d_h$ channels via a branch-specific $1\times1\times1$ convolution $\Pi_\ell^{m}$ and aggregate them using learnable softmax weights:
\begin{equation}
    w_\ell^{m} = \frac{\exp(a_\ell^{m})}{\sum_{r\in\mathcal{S}}\exp(a_r^{m})},
    \qquad
    F_{m} = \sum_{\ell\in\mathcal{S}} w_\ell^{m}\, \Pi_\ell^{m}\bigl(\mathcal{H}_{\mathrm{tar}}^{\ell}\bigr),
    \label{eq:feature-fusion}
\end{equation}
where logits $a_\ell^{m}$ are initialized to $0$ (yielding uniform initial weights $w_\ell^{m}=1/\lvert\mathcal{S}\rvert$). The resulting task-specific features $F_P$ and $F_C$ are fed into the pose readout head $D_{\phi_P}$ and camera trajectory readout head $D_{\phi_C}$, respectively. We denote the branch-specific fusion parameters by $\eta_P=\{\Pi_\ell^P, a_\ell^P\}_{\ell\in\mathcal{S}}$ and $\eta_C=\{\Pi_\ell^C, a_\ell^C\}_{\ell\in\mathcal{S}}$, and collect all geometric readout parameters as $\Phi=\{\eta_P,\eta_C,\phi_P,\phi_C\}$.

\subsection{Pose and Camera Supervision}
\label{sec:geometry-heads}
Both readout heads operate at the VAE latent resolution ($4\times$ temporal compression). Each latent step $k\in\{0,\dots,K-1\}$ aligns with an anchor frame at $t(k)=4k$ of the target video (i.e., frames $0, 4, 8, 12, \dots$), from which we sample ground-truth pose and camera labels.

\noindent\textbf{Human Pose Prediction.}
From $F_P$, the pose head $D_{\phi_P}$ predicts 2D joint heatmaps $\widehat{M}_{k,j} \in \mathbb{R}^{H \times W}$ for joint $j$ at step $k$. Ground-truth heatmaps $M_{k,j}^{*}$ are rendered by placing Gaussian kernels at the target 2D joint coordinates on the $H \times W$ grid. We optimize $D_{\phi_P}$ via masked MSE:
\begin{equation}
    \mathcal{L}_{\mathrm{pose}}
    = \frac{1}{N_P H W}
    \sum_{k,j}m_{k,j}
    \left\|\widehat{M}_{k,j}-M_{k,j}^{*}\right\|_F^2,
    \label{eq:pose-loss}
\end{equation}
where $m_{k,j}\in\{0,1\}$ indicates joint validity and $N_P=\max(1,\sum_{k,j}m_{k,j})$.

\noindent\textbf{Camera Trajectory Prediction.}
From $F_C$, the camera trajectory readout head $D_{\phi_C}$ predicts each anchor frame's camera pose relative to the initial anchor frame ($k=0$). Given world-to-camera extrinsics $E_k \in \mathrm{SE}(3)$, the relative transformation is defined as:
\begin{equation}
    A_k = E_k E_0^{-1}
    =
    \begin{bmatrix}
        R_k^{\mathrm{rel}} & u_k^{\mathrm{rel}} \\
        0 & 1
    \end{bmatrix},
    \qquad A_0=I,
    \label{eq:relative-camera}
\end{equation}
which canonicalizes world origin and orientation conventions across diverse video sources.

$D_{\phi_C}$ outputs a 3D translation $\widehat{u}_k^{\mathrm{rel}}$ and a continuous 6D rotation~\cite{zhou2019continuity}, mapped to $\widehat{R}_k^{\mathrm{rel}} \in \mathrm{SO}(3)$ via Gram--Schmidt orthogonalization. The camera loss combines rotation and translation terms with weights $\alpha_R, \alpha_T$:
\begin{equation}
    \mathcal{L}_{\mathrm{camera}}
    = \alpha_R\mathcal{L}_{\mathrm{rot}}
    + \alpha_T\mathcal{L}_{\mathrm{trans}},
    \label{eq:camera-loss}
\end{equation}
\begin{equation}
    \begin{aligned}
        \mathcal{L}_{\mathrm{rot}} &= \frac{1}{N_C}\sum_{k\in\mathcal{K}_C}
        d_{\mathrm{SO}(3)}
        \bigl(\widehat{R}_k^{\mathrm{rel}},R_k^{\mathrm{rel}}\bigr)^2, \\
        \mathcal{L}_{\mathrm{trans}} &= \frac{1}{N_C}\sum_{k\in\mathcal{K}_C}\rho
        \bigl(\widehat{u}_k^{\mathrm{rel}}-u_k^{\mathrm{rel}}\bigr),
    \end{aligned}
    \label{eq:camera-rot-trans}
\end{equation}
where $\mathcal{K}_C \subseteq \{1,\dots,K-1\}$ indexes valid non-initial anchor frames, $N_C=\max(1,|\mathcal{K}_C|)$, $d_{\mathrm{SO}(3)}$ is the geodesic distance, and $\rho(\cdot)$ is the component-wise Smooth L1 loss.

\begin{figure*}[t]
    \centering
    \includegraphics[width=0.95\textwidth]{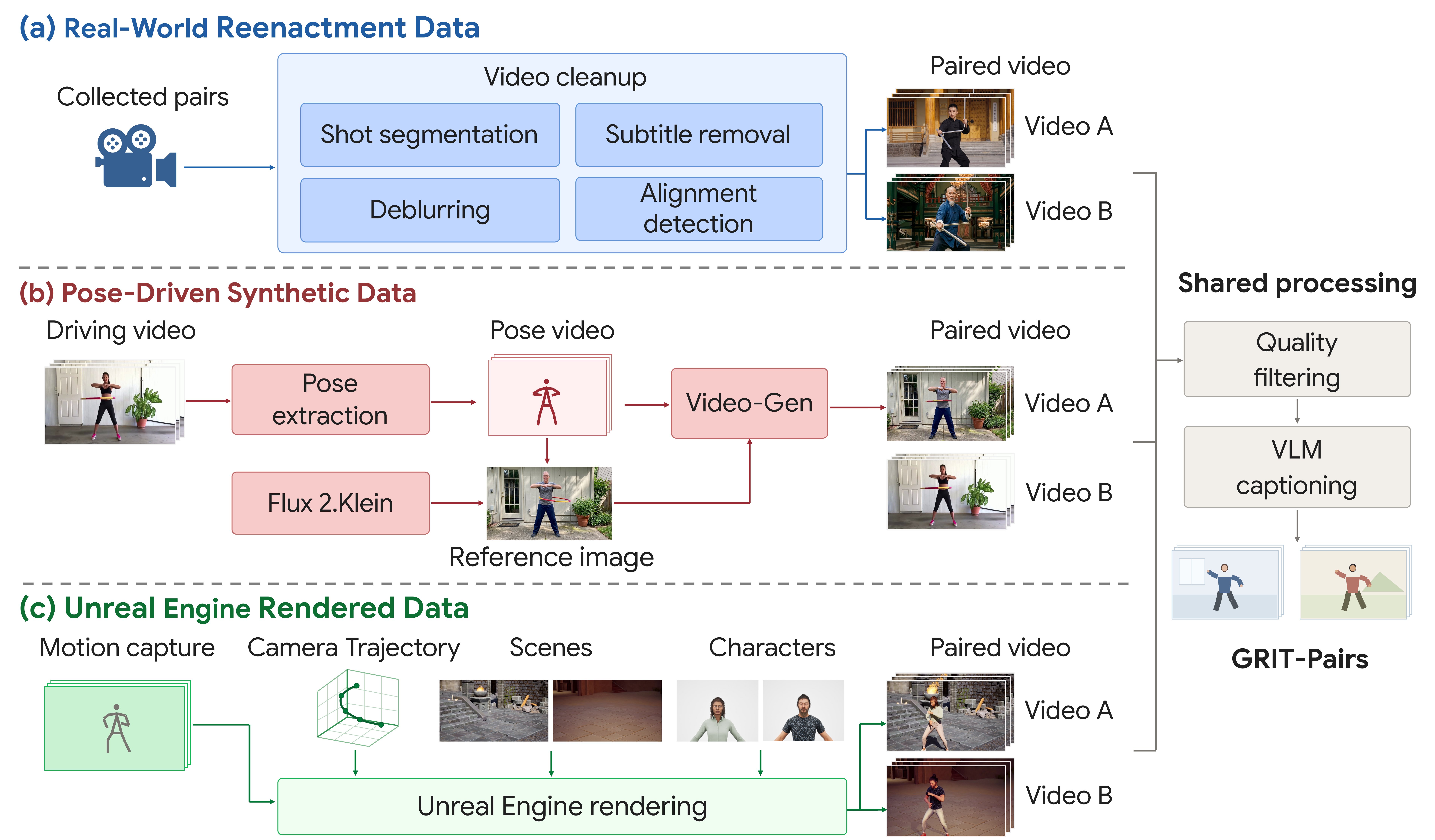}\vspace{-2mm}
    \caption{Cross-identity pair construction pipeline. Real-world reenactment, pose-driven synthesis, and UE rendering provide paired videos, followed by quality filtering and video captioning.}\vspace{-3mm}
    \label{fig:GRIT-data-pipeline}
\end{figure*}

\subsection{Two-Stage Geometric Regularization}
\label{sec:optimization}

To prevent randomly initialized readout heads from injecting noisy gradients into the pretrained backbone early in training, we adopt a two-stage optimization scheme under the joint geometric objective:
\begin{equation}
\mathcal{L}_{\mathrm{geo}}(\theta,\Phi)
= \lambda_P\mathcal{L}_{\mathrm{pose}}(\theta,\eta_P,\phi_P)
+ \lambda_C\mathcal{L}_{\mathrm{camera}}(\theta,\eta_C,\phi_C),
\label{eq:geo-loss}
\end{equation}
where $\lambda_P$ and $\lambda_C$ weight the human pose and camera trajectory losses.

\noindent\textbf{Stage 1: Geometric Readout Initialization.}
We freeze the pretrained backbone $\theta_0$ and optimize only the readout parameters $\Phi^{\star} = \arg\min_{\Phi}\mathcal{L}_{\mathrm{geo}}(\theta_0,\Phi)$ to decode poses and camera trajectories from intermediate DiT features.

\noindent\textbf{Stage 2: Geometry-Constrained Backbone Fine-Tuning.}
We freeze all geometric readout parameters $\Phi^{\star}$ and fine-tune the DiT backbone $\theta$ jointly with the Flow Matching generation loss and the geometric loss:
\begin{equation}
    \mathcal{L}(\theta;s)
    = \mathcal{L}_{\mathrm{gen}}(\theta)
    + \beta(s)\mathcal{L}_{\mathrm{geo}}(\theta,\Phi^{\star}),
    \label{eq:total-loss}
\end{equation}
where $\beta(s)$ linearly warms up over training step $s$. During this stage, geometric gradients backpropagate through the frozen readout heads into $\theta$, regularizing intermediate representations to preserve pose structure and camera motion during denoising. At inference time, the readout modules $\Phi^{\star}$ are discarded, incurring zero additional computational overhead.

\subsection{Cross-Identity Pair Construction}
\label{sec:data-pipeline}

\begin{table*}[t]
  \centering
  \small 
  \setlength{\tabcolsep}{10pt}
  \caption{Quantitative comparison of perceptual quality on GRIT-Bench. ``Driving Cond.'' denotes the motion input modality required at inference (Pose: human skeletal pose; Mask: foreground segmentation mask; RGB: raw driving video). The best and second-best results in each column are highlighted in \textbf{bold} and \underline{underlined}, respectively.}\vspace{-3mm}
  \label{tab:main_comparison}
  \begin{tabular}{lcccccc}
    \toprule
    Method & Driving Cond. & VQ $\uparrow$ & TC $\uparrow$ & AC $\uparrow$ & MA $\uparrow$ & CF $\uparrow$ \\
    \midrule
    MultiAnimate~\cite{hu2026multianimate} & Pose & 3.411 & 3.411 & 3.693 & 3.557 & 3.786 \\
    One-to-All Animation~\cite{shi2026one} & Pose & 3.500 & 3.479 & 3.776 & 3.406 & 3.688 \\
    SteadyDancer~\cite{zhang2025steadydancer} & Pose & 3.693 & 3.688 & \underline{3.964} & 3.568 & 3.734 \\
    \midrule
    Wan-Animate-2~\cite{wang2026wan} & RGB & 3.594 & 3.661 & 3.870 & 3.583 & 3.781 \\
    SCAIL-2~\cite{yan2026scail2} & RGB + Mask & \underline{3.703} & \underline{3.719} & 3.938 & \underline{3.745} & \underline{3.870} \\
    \textbf{GRIT (Ours)} & RGB & \textbf{3.823} & \textbf{3.823} & \textbf{3.969} & \textbf{3.844} & \textbf{3.953} \\
    \bottomrule
  \end{tabular}
\end{table*}

\begin{table*}[t]
  \centering
  \small
  \setlength{\tabcolsep}{7pt}
  \caption{Quantitative comparison of geometric accuracy on GRIT-Bench. Arrows indicate whether lower ($\downarrow$) or higher ($\uparrow$) is better.}\vspace{-3mm}
  \label{tab:geo_comparison}
  \begin{tabular}{lcccccccc}
    \toprule
    & \multicolumn{3}{c}{Pose} & \multicolumn{4}{c}{Camera} \\
    \cmidrule(lr){2-4}\cmidrule(lr){5-8}
    Method & MBAE $\downarrow$ & VelCorr $\uparrow$ & MPJPE $\downarrow$
    & RotErr $\downarrow$ & RRE $\downarrow$ & RTE $\downarrow$ & TransErr $\downarrow$ \\
    \midrule
    MultiAnimate~\cite{hu2026multianimate} & \underline{19.32} & \underline{0.334} & \underline{0.239} & \underline{4.864} & \underline{1.629} & 0.874 & 0.862 \\
    One-to-All Animation~\cite{shi2026one} & 26.59 & 0.248 & 0.326 & 5.664 & 1.830 & 0.898 & 0.894 \\
    SteadyDancer~\cite{zhang2025steadydancer} & 24.06 & 0.262 & 0.299 & 6.459 & 1.929 & 0.870 & 0.847 \\
    \midrule
    Wan-Animate-2~\cite{wang2026wan} & 21.82 & 0.215 & 0.269 & 7.965 & 2.686 & 0.869 & 0.845 \\
    SCAIL-2~\cite{yan2026scail2} & 20.57 & 0.332 & 0.261 & 5.285 & 2.047 & \underline{0.836} & \underline{0.813} \\
    \midrule
    \textbf{GRIT (Ours)} & \textbf{18.68} & \textbf{0.345} & \textbf{0.233} & \textbf{3.461} & \textbf{1.324} & \textbf{0.785} & \textbf{0.751} \\
    \bottomrule
  \end{tabular}
\end{table*}

End-to-end cross-identity motion transfer requires video pairs with aligned actions and camera trajectories across distinct subjects. To jointly ensure realistic motion dynamics, diverse characters and scenes, and motion controllability, we construct \textbf{GRIT-Pairs} ($35{,}000$ pairs) via a complementary three-source pipeline (Fig.~\ref{fig:GRIT-data-pipeline}):

\noindent\textbf{Real-World Reenactment Data ($10{,}000$ pairs).}
We collect film and martial arts remake videos, where different performers recreate the same actions and camera movements across single- and multi-person interactions. These clips capture rapid movements and complex camera trajectories in natural scenes. To ensure visual quality and motion alignment, we first segment raw footage into $3\text{--}5\,$s clips via shot boundary detection~\cite{soucek2024transnet}. We then perform quality filtering, subtitle removal~\cite{zi2026minimax}, and deblurring~\cite{jin2026realvdeblur}, followed by temporal and geometric alignment verification.

\noindent\textbf{Pose-Driven Synthetic Data ($15{,}000$ pairs).}
We extract pose sequences from real videos in HyperMotionX~\cite{xu2025hypermotionx} and condition FLUX.2-Klein~\cite{bfl2026flux2klein} on the initial pose to synthesize a reference image with a novel character appearance, body shape, and scene. We then animate this reference image using the extracted pose sequence via SCAIL~\cite{yan2026scail} and Wan-Animate~\cite{cheng2025wan}, pairing the generated video with the original real video to scale up character and scene diversity.

\noindent\textbf{UE-Rendered Data ($10{,}000$ pairs).}
We retarget $3{,}837$ motion capture sequences onto $66$ characters across $237$ 3D scenes in Unreal Engine under static, preset, and subject-tracking camera trajectories. We pair videos sharing identical action--camera configurations across different characters and scenes, obtaining controllable motion with exact geometric ground truth.

\noindent\textbf{Unified Annotation and Filtering.}
Across all three sources, we apply a unified annotation and filtering pipeline to standardize supervision. Specifically, we generate motion- and camera-aware captions using Qwen 3.8~\cite{qwen38}, and extract ground-truth 2D poses and camera trajectories from the target video of each training pair. For UE-rendered data, these geometric labels are exported directly from the rendering engine. For synthetic and real-world data, they are estimated using DWPose~\cite{yang2023effective} and ViPE~\cite{huang2025vipe}, followed by confidence-based filtering to discard frames with severe occlusion or tracking jitter.

\begin{figure*}[t]
    \centering
    \includegraphics[width=\textwidth]{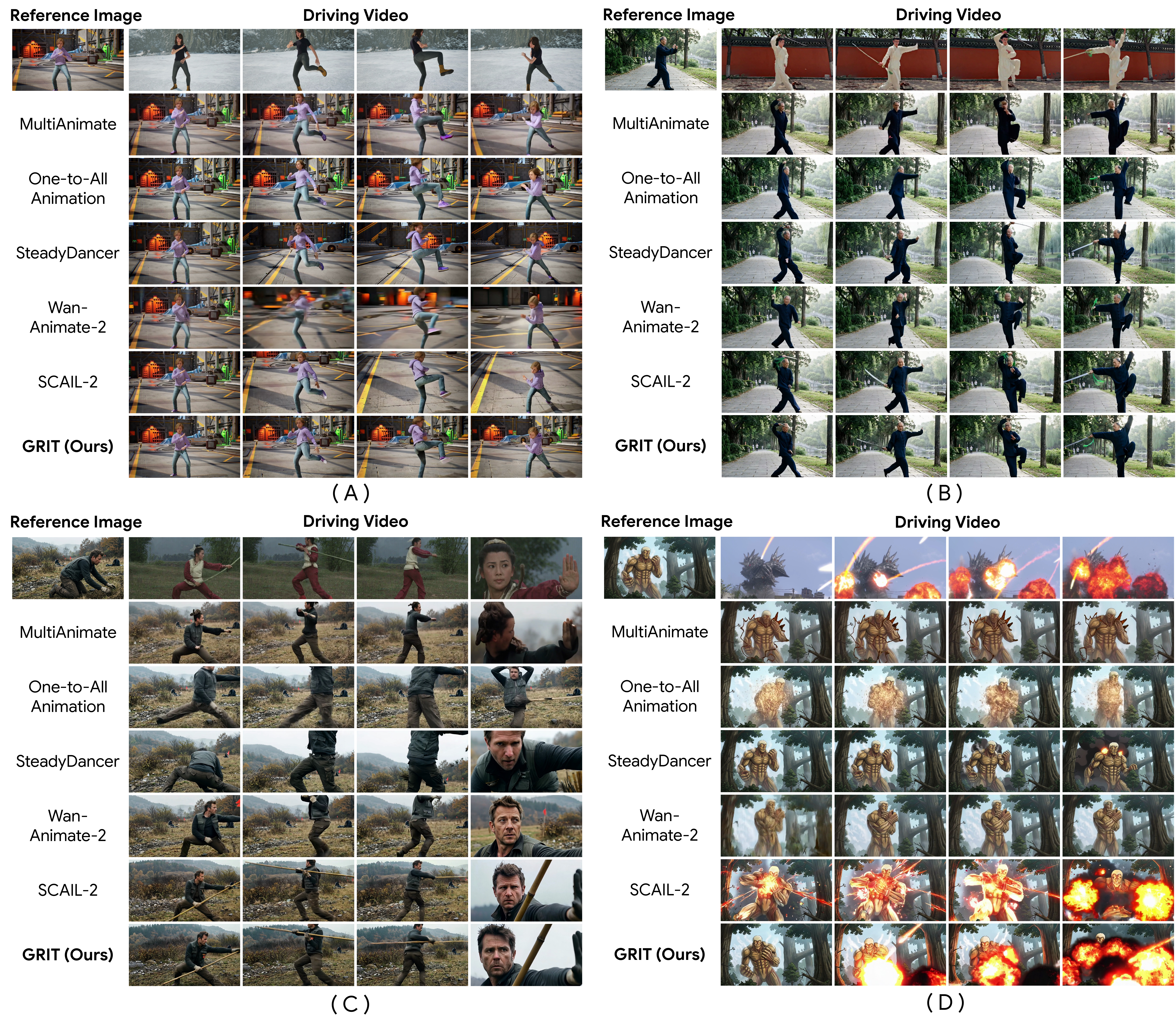}\vspace{-3mm}
    \caption{Qualitative comparisons on GRIT-Bench across four scenarios: (A) consecutive kicks under a backward-moving camera, (B) routine martial arts movements, (C) wide-shot staff spinning followed by a push-in to a close-up, and (D) a non-humanoid character with missile and explosion effects. GRIT accurately transfers both character actions and camera trajectories while preserving visual quality.}
    \label{fig:qualitative_main}
\end{figure*}

\section{Experiments}
\label{sec:experiments}

\subsection{GRIT-Bench}
\label{sec:benchmark}
Video motion transfer currently lacks a unified, open-source benchmark, especially one that jointly evaluates complex human actions and dynamic camera movements. To bridge this gap, we introduce \textbf{GRIT-Bench}, a public benchmark of $192$ pairs spanning three subsets: (1) $45$ UE-rendered clips with diverse camera trajectories and actions; (2) $80$ real-world film clips featuring rapid camera movements and large-scale limb interactions; and (3) $67$ high-dynamic action clips sampled from X-Dance~\cite{zhang2025steadydancer} and HyperMotionX~\cite{xu2025hypermotionx}. Each driving video is paired with a synthesized target reference image and a detailed text prompt captioned by Qwen 3.8~\cite{qwen38}. All test samples, including their underlying UE motion capture sequences, are strictly disjoint from the GRIT-Pairs training set.

\subsection{Experimental Setup}
\label{sec:experimental-setup}

\noindent\textbf{Training and Implementation Details.}
We build GRIT upon the Wan2.1-I2V-14B~\cite{wan2025wan} DiT backbone and train on 480p clips of $49\text{--}121$ frames using FSDP2. In Stage~1, we freeze the backbone and train the geometric readout heads for $500$ steps using AdamW at a learning rate of $5\times10^{-4}$ and a batch size of $8$, sampling timesteps $\tau\in[0,0.5]$ where intermediate features retain clear geometric structure. In Stage~2, we freeze the readout heads and fine-tune the backbone for $7{,}000$ steps using AdamW with a batch size of $32$, a weight decay of $0.01$, and a learning rate of $5\times10^{-6}$, applying $500$-step linear warmup to both the learning rate and the geometric loss weight $\beta(s)$.

\noindent\textbf{Evaluation Metrics.}
We evaluate character and camera motion transfer performance from both perceptual and geometric perspectives:

\noindent 1. Perceptual VLM Metrics. Using Gemini 3.8~\cite{google2026gemini38flash}, we score aligned driving--generated video pairs on a $1$--$5$ scale across five dimensions: Visual Quality (\textbf{VQ}), Temporal Consistency (\textbf{TC}), Appearance Consistency (\textbf{AC}), Motion Accuracy (\textbf{MA}), and Camera Following (\textbf{CF}).

\noindent 2. 3D Pose Metrics. We extract 3D keypoints from both driving and generated videos via NLF~\cite{sarandi2024neural}. To eliminate cross-identity scale differences, we evaluate only on confident joints and normalize poses by the hip center and torso length: (1) \textbf{MBAE} ($^\circ$), mean angle error across limb bones; (2) \textbf{VelCorr}, mean per-joint Pearson correlation of frame-to-frame velocities; and (3) \textbf{MPJPE}, mean Euclidean distance error of normalized keypoints.

\noindent 3. Camera Trajectory Metrics. We estimate per-frame world-to-camera extrinsics via ViPE~\cite{huang2025vipe} and compute: (1) \textbf{RotErr} ($^\circ$), global rotation trajectory error relative to the initial frame across the full sequence; (2) \textbf{RRE} ($^\circ$), relative rotation error over adaptive local temporal windows; (3) \textbf{RTE}, relative translation error over adaptive local temporal windows; and (4) \textbf{TransErr}, global translation trajectory error across the full sequence.

\subsection{Comparisons with State-of-the-Art Methods}
\noindent\textbf{Quantitative Results.}
Tables~\ref{tab:main_comparison} and~\ref{tab:geo_comparison} report the perceptual and geometric evaluation results on GRIT-Bench. GRIT achieves state-of-the-art performance across all perceptual metrics as well as geometric metrics. Among pose-driven approaches, SteadyDancer~\cite{zhang2025steadydancer} tends to produce small-amplitude motions around the reference image; while this maintains high visual quality and appearance consistency, it sacrifices geometric fidelity under complex actions. One-to-All Animation~\cite{shi2026one} shows the weakest overall motion alignment. MultiAnimate~\cite{hu2026multianimate} achieves the second-best pose accuracy through skeletal constraints; however, relying solely on sparse poses without driving-video context degrades its visual quality and temporal consistency. In contrast, the RGB-driven Wan-Animate-2~\cite{wang2026wan} relies on a dual-branch design with local sparse attention. Under rapid motion, this architecture suffers from visual artifacts and viewpoint drift, resulting in lower perceptual and geometric metrics. Meanwhile, SCAIL-2~\cite{yan2026scail2} tends to induce camera shifts during large character movements, resulting in large camera rotation errors. By introducing joint pose and camera supervision during training, GRIT achieves accurate character motion and camera trajectory transfer while maintaining the highest visual perceptual quality.

\begin{table*}[t]
  \centering
  \small
  \setlength{\tabcolsep}{6.5pt}
  \caption{Ablation study on auxiliary geometric supervision (geometric metrics).}\vspace{-3mm}
  \label{tab:ablation_geo}
  \begin{tabular}{lcccccccc}
    \toprule
    & \multicolumn{3}{c}{Pose} & \multicolumn{4}{c}{Camera} \\
    \cmidrule(lr){2-4}\cmidrule(lr){5-8}
    Method & MBAE $\downarrow$ & VelCorr $\uparrow$ & MPJPE $\downarrow$
    & RotErr $\downarrow$ & RRE $\downarrow$ & RTE $\downarrow$ & TransErr $\downarrow$ \\
    \midrule
    Baseline & 19.70 & 0.336 & 0.245 & 3.866 & 1.418 & 0.789 & 0.754 \\
    + Cam.\ Sup. & 19.82 & 0.324 & 0.249 & \textbf{3.453} & \textbf{1.291} & \underline{0.786} & \underline{0.752} \\
    + Pose Sup. & \textbf{18.61} & \textbf{0.349} & \textbf{0.231} & 3.799 & 1.452 & 0.801 & 0.771 \\
    \midrule
    \textbf{GRIT (Joint Sup.)} & \underline{18.68} & \underline{0.345} & \underline{0.233} & \underline{3.461} & \underline{1.324} & \textbf{0.785} & \textbf{0.751} \\
    \bottomrule
  \end{tabular}\vspace{-3mm}
\end{table*}

\begin{table}[t]
  \centering
  \small
  \setlength{\tabcolsep}{5pt}
  \caption{Ablation study on auxiliary geometric supervision (perceptual metrics). All four configurations are fine-tuned on GRIT-Pairs using identical training steps and hyperparameters, varying only the training-time auxiliary objectives.}\vspace{-3mm}
  \label{tab:ablation_vlm}
  \begin{tabular}{lccccc}
    \toprule
    Method & VQ $\uparrow$ & TC $\uparrow$ & AC $\uparrow$ & MA $\uparrow$ & CF $\uparrow$ \\
    \midrule
    Baseline & 3.792 & \underline{3.807} & \underline{3.953} & 3.797 & 3.865 \\
    + Cam.\ Sup. & 3.734 & 3.776 & 3.932 & 3.797 & \underline{3.922} \\
    + Pose Sup. & \underline{3.797} & 3.797 & 3.938 & \underline{3.818} & 3.880 \\
    \midrule
    \textbf{GRIT (Joint Sup.)} & \textbf{3.823} & \textbf{3.823} & \textbf{3.969} & \textbf{3.844} & \textbf{3.953} \\
    \bottomrule
  \end{tabular}\vspace{-3mm}
\end{table}

\noindent\textbf{Qualitative Results.}
Fig.~\ref{fig:qualitative_main} presents qualitative comparisons across four scenarios. In (A), nearly all methods reproduce the kicking poses. For camera motion, pose-driven methods rely solely on 2D-pose scaling and text prompts, leading to inaccurate camera trajectories; meanwhile, Wan-Animate-2 introduces violent horizontal camera rotation and motion blur during the roundhouse kick. SCAIL-2 accumulates downward pitch drift as the subject squats, ending in a high-angle view. In contrast, GRIT accurately transfers both the kicking actions and the backward camera translation. In (B), the first four baselines only follow partial movements, whereas SCAIL-2 tracks the full sequence at the cost of limb and facial distortions. GRIT achieves the best appearance preservation, visual quality, and motion accuracy. In (C), only SCAIL-2 and GRIT complete the wide-shot character spinning. MultiAnimate forces pose alignment at the expense of subject appearance, and all pose-driven methods fail completely once the camera pushes into a close-up. GRIT keeps the action and staff stable throughout and aligns closely with the driving viewpoint in the close-up. In (D), non-humanoid anatomy and VFX occlusion cause external pose and mask estimators to fail. One-to-All Animation suffers from pixelated artifacts due to pose jitter and Wan-Animate-2 fails to transfer the motion. Meanwhile, misled by erroneous masks, SCAIL-2 omits the incoming missiles and generates an unprompted explosion with mismatched subject motion. GRIT successfully transfers both the monster's actions and the full process of incoming missiles triggering the explosion.

\subsection{Ablation Study}
\label{sec:ablation}
To validate the individual contributions of GRIT-Pairs and geometric supervision, we compare four training variants under identical hyperparameters in Tables~\ref{tab:ablation_geo} and~\ref{tab:ablation_vlm}. First, comparing against existing state-of-the-art methods in Tables~\ref{tab:main_comparison} and~\ref{tab:geo_comparison}, our Baseline, trained on GRIT-Pairs using only the flow-matching loss, already surpasses existing approaches across most perceptual and camera metrics, confirming the effectiveness of multi-source data pairs in improving motion transfer. Second, introducing camera supervision (+ Cam. Sup.) or pose supervision (+ Pose Sup.) individually enables the model to achieve optimal performance on its respective geometric branch, but leads to a slight drop in the unconstrained branch as well as several perceptual metrics. This indicates that single-branch geometric constraints tend to bias the model toward a single optimization objective, creating a trade-off among pose, camera, and visual quality. 
When dual-branch supervision is jointly introduced, GRIT effectively balances the optimization of both geometric objectives. Its pose and camera rotation metrics rank second only to the single-branch variants, while achieving the best performance on camera translation metrics. More importantly, joint supervision eliminates the visual degradation caused by single-branch constraints, achieving the best results across all perceptual metrics.
\section{Conclusion}
\label{sec:conclusion}
We presented GRIT, a geometry-supervised end-to-end video generation framework for cross-identity character and camera motion transfer. GRIT employs a two-stage optimization strategy that first initializes lightweight pose and camera readout heads, and subsequently freezes them to regularize intermediate DiT representations with explicit 2D skeletal and 3D camera trajectory constraints. At inference time, these readout modules are discarded, allowing the model to operate purely on raw RGB driving videos without external pose estimators or segmentation masks. To support scalable training and standardized evaluation under complex dynamics, we further introduced the multi-source paired dataset GRIT-Pairs and the benchmark GRIT-Bench. Extensive comparisons and ablations demonstrate that joint pose and camera supervision consistently improves visual quality, temporal coherence, and motion fidelity over both pose-guided and video-driven baselines. GRIT provides a practical paradigm for injecting geometric priors into video models without incurring inference-time overhead.

{
    \small
    \bibliographystyle{ieeenat_fullname}
    \bibliography{main}
}

\appendix
\clearpage
\maketitlesupplementary
\begin{figure*}[t]
    \centering
    \includegraphics[width=\linewidth]{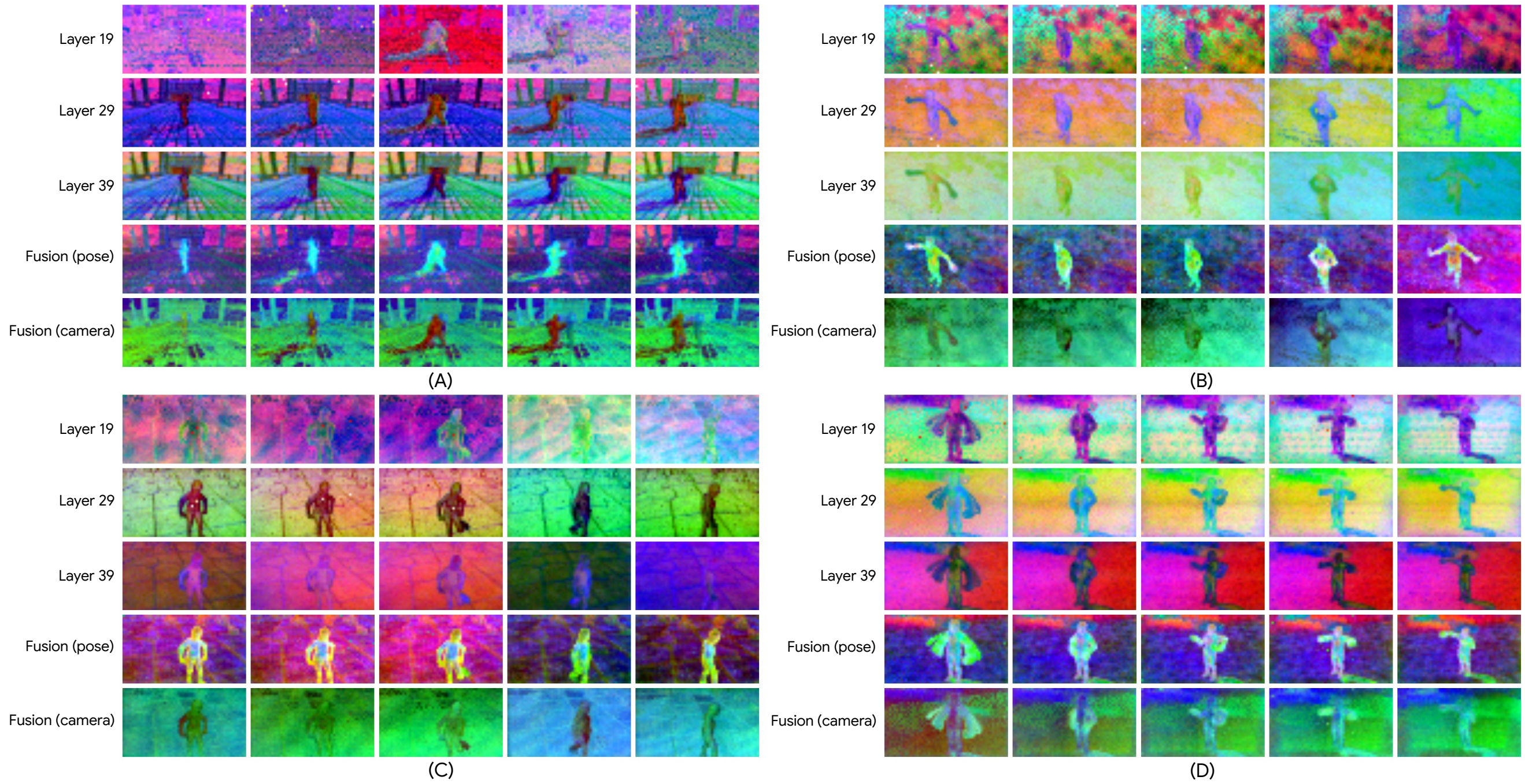}\vspace{-3mm}
    \caption{\textbf{Joint-frame token PCA across selected layers and fused heads.} Top-3 principal components of generated-frame tokens are mapped to RGB across four test samples (A)--(D). Unlike individual layers L19, L29, and L39, multi-layer fusion consistently isolates foreground subjects for $F_P$ and rigid background progressions for $F_C$.}
    \label{fig:pca_fusion}
\end{figure*}

\section{Analysis of Multi-Layer Fusion}
\label{appendix:readout_analysis}

To validate our multi-layer selection $\mathcal{S}=\{19, 29, 39\}$ and task-specific fusion in Sec.~\ref{sec:feature-supervision}, we run joint-frame PCA over the generated frames of four test samples and project the top-3 principal components into RGB space. Fig.~\ref{fig:pca_fusion}(A)--(D) compares the individual layers L19, L29, and L39 against the fused features $F_P$ and $F_C$.

\noindent\textbf{Instability of Single Layers.}
As shown in Fig.~\ref{fig:pca_fusion}, no single depth provides clean foreground--background separation across all samples. In (A), L19 is heavily corrupted by noise, and clear subject and scene structures only appear at L29 and L39. In (B) and~(C), L29 yields the strongest foreground contrast, whereas L19 exhibits noticeable background clutter and L39 loses subject contrast. Conversely, in (D), L29 shows low contrast, while L19 and L39 produce cleaner separation. These cases show that the optimal geometric depth varies across samples, making single-layer supervision unreliable.

\noindent\textbf{Task-Adaptive Disentanglement via Fusion.}
In contrast, the fused features $F_P$ and $F_C$ in Fig.~\ref{fig:pca_fusion} resolve this variability and adapt to each task. Regardless of how individual layers degrade on a given sample, $F_P$ adaptively extracts and amplifies foreground human cues across depths while suppressing background clutter, yielding sharp, temporally coherent subject representations. Conversely, $F_C$ attenuates the dynamic human foreground to reduce motion bias, while preserving rigid background geometry and smooth temporal background progressions that support global camera estimation.

\section{GRIT-Bench Construction}
\label{appendix:bench-construction}

\noindent\textbf{Target Reference Images.}
For UE clips, we directly use the first frame of each paired cross-identity render as the reference image. For all remaining clips, we synthesize the reference image from the first frame of the driving video. First, Qwen 3.8-Max inspects the initial frame and writes an editing prompt that changes the subject's identity, clothing, scene, and lighting within the same visual style, while preserving the pose, framing, and viewpoint. We then feed the first frame and this prompt into Nano Banana 2.1 to generate the edited reference image.

\noindent\textbf{Unified Video Captioning.}
For both GRIT-Pairs and GRIT-Bench, we use Qwen 3.8-Max to generate a 90--140-word text prompt from the reference image and the driving video. It combines the subject and scene from the reference image with the actions, object interactions, and camera motion from the driving video. We instruct the model to ignore the subject appearance and background in the driving video and directly describe the target video to be generated. The full captioning prompt is provided in Sec.~\ref{appendix:vlm-captioning-prompt}.

\section{Experimental Settings}
\label{appendix:experimental-settings}

For all baseline methods in our experiments, we use their officially provided open-source weights, code, and recommended inference configurations. Except for Wan-Animate-2, which is built on Wan2.2-14B, all other methods are based on the Wan2.1-14B backbone.
\begin{itemize}
    \item \textbf{MultiAnimate}: We use the Euler solver with 50 sampling steps, setting the timestep shift to 5.0 and the classifier-free guidance (CFG) scale to~1.5.
    \item \textbf{One-to-All Animation}: We use the Euler solver with 30 sampling steps, setting the timestep shift to 7.0 and applying dual CFG scales of 2.0 for reference-image conditioning and 1.5 for pose conditioning.
    \item \textbf{SteadyDancer}: We use the UniPC solver with 40 sampling steps, setting the timestep shift to 5.0, the text CFG scale to 5.0, and the condition CFG scale to 1.0, under a dynamic condition guidance schedule from 0.1 to~0.4.
    \item \textbf{Wan-Animate-2}: We use DPM-Solver++ with 40 sampling steps, setting the timestep shift to 5.0 and the CFG scale to~3.0. Following its official implementation, we generate separate driving and reference prompts using Qwen 3.8-Max.
    \item \textbf{SCAIL-2}: We use the UniPC solver with 40 sampling steps, setting the timestep shift to 3.0 and the CFG scale to~5.0.
    \item \textbf{GRIT (Ours)}: We use the UniPC solver with 40 sampling steps, setting the timestep shift to 5.0 and the CFG scale to~4.0.
\end{itemize}

\section{Evaluation Protocol}
\label{appendix:evaluation-protocol}

\subsection{VLM Evaluation}
\label{appendix:vlm-evaluation}

\noindent\textbf{Inputs.}
We evaluate all methods using Gemini 3.8 Flash, sampling both the driving and generated videos at 2~FPS. Each sampled driving frame is concatenated side by side with its corresponding generated frame, with the driving frame on the left and the generated frame on the right, and the pairs are arranged chronologically alongside the reference image.

\noindent\textbf{Rubric and Output.}
For each sample, the model outputs a 1--5 integer score and supporting evidence for each of the five dimensions: VQ assesses the generated video independently, TC evaluates subject stability and temporal continuity, AC measures consistency with the reference image, and MA and CF compare subject and camera motion against the driving video. For CF, the model is instructed to judge camera motion from the background rather than subject movement. The full prompts, scoring rubric, and response format are provided at the end of the supplement in Sec.~\ref{appendix:vlm-evaluation-prompts}.

\subsection{3D Pose Evaluation}

\noindent\textbf{Joint Extraction and Validity.}
We use NLF to extract 3D joints from both videos, evaluating 13 corresponding joints: the head and the left and right shoulders, elbows, wrists, hips, knees, and ankles. A joint estimate is treated as confident if its predicted uncertainty is below 300~mm. A clip is included if a person is detected in at least half of the driving frames and at least half of the driving bone segments have confident endpoints.

\noindent\textbf{Mean Bone Angle Error (MBAE).}
Let $x_{tj}^{s}\in\mathbb{R}^3$ denote joint $j$ at frame $t$ of the driving ($s=d$) or generated ($s=g$) video. For each of the 12 limb and torso bones $b=(i,j)$, we form the bone vector $b_t^s=x_{tj}^s-x_{ti}^s$ and compute the angular error in degrees:
\begin{equation}
    \theta_{tb}=\frac{180}{\pi}\arccos\!\left(
        \operatorname{clip}_{[-1,1]}\!\left(
        \frac{b_t^d\cdot b_t^g}{\|b_t^d\|_2\|b_t^g\|_2}\right)\right).
\end{equation}
MBAE averages $\theta_{tb}$ over all frame--bone pairs with confident driving endpoints.

\noindent\textbf{Mean Per-Joint Position Error (MPJPE).}
To remove global translation and scale differences, we normalize each frame independently by centering the skeleton at the hip midpoint $h_t^s$ and dividing by the torso length between the shoulder midpoint $q_t^s$ and $h_t^s$:
\begin{equation}
    \widetilde{x}_{tj}^s=\frac{x_{tj}^s-h_t^s}{\|q_t^s-h_t^s\|_2}.
\end{equation}
On frames with valid normalized poses, we compute
\begin{equation}
    e_t=\frac{1}{|\mathcal{J}_t|}\sum_{j\in\mathcal{J}_t}
        \|\widetilde{x}_{tj}^{g}-\widetilde{x}_{tj}^{d}\|_2,
\end{equation}
where $\mathcal{J}_t$ denotes the set of confident joints at frame $t$, and average $e_t$ across frames. Because the poses are not rotationally aligned, this metric also penalizes differences in body orientation.

\noindent\textbf{Velocity Correlation (VelCorr).}
From consecutive normalized pose differences $\Delta\widetilde{x}_{tj}^s=\widetilde{x}_{t+1,j}^s-\widetilde{x}_{tj}^s$, we compute the Pearson correlation between the driving and generated velocity sequences for each joint and coordinate axis, and average over all valid joint--axis pairs.

\subsection{Camera Evaluation}
We estimate camera trajectories for both videos using ViPE and convert them to world-to-camera extrinsics $(R_t^s, u_t^s)$. All metrics are computed on frames where both videos have valid poses without interpolating missing frames, with $t=0$ denoting the first shared valid frame.

\noindent\textbf{Global Rotation Error (RotErr).}
We express each camera orientation relative to the initial frame as $D_t^s=R_0^s(R_t^s)^\top$ and compute the mean geodesic angle error in degrees:
\begin{equation}
    \mathrm{RotErr}=\frac{180}{\pi}\operatorname{mean}_t
        \operatorname{ang}\bigl((D_t^d)^\top D_t^g\bigr),
\end{equation}
where $\operatorname{ang}(A)=\arccos\bigl(\operatorname{clip}_{[-1,1]}((\operatorname{tr}(A)-1)/2)\bigr)$.

\noindent\textbf{Global Translation Error (TransErr).}
From camera centers $c_t^s=-(R_t^s)^\top u_t^s$, we represent displacements in the initial camera frame as $p_t^s=R_0^s(c_t^s-c_0^s)$. To resolve monocular scale ambiguity, we fit a single nonnegative scale factor $\alpha$ to the generated trajectory and normalize the residual by the driving displacement norm:
\begin{align}
    \alpha &= \max\!\left(0, \frac{\sum_t (p_t^d)^\top p_t^g}
                                       {\sum_t\|p_t^g\|_2^2}\right),\\
    \mathrm{TransErr} &= \sqrt{\frac{\sum_t\|\alpha p_t^g-p_t^d\|_2^2}
                                      {\sum_t\|p_t^d\|_2^2}}.
\end{align}
Clips with static driving cameras are excluded from TransErr.

\noindent\textbf{Local Camera Errors (RRE and RTE).}
In addition to global trajectory errors, we report relative rotation error (RRE) and relative translation error (RTE) evaluated over adaptive local temporal segments (up to $1\,\mathrm{s}$). These local metrics complement RotErr and TransErr, which evaluate the full trajectory.

\section{Additional Qualitative Comparisons}
\label{appendix:qualitative-comparisons}

\begin{figure*}[p]
    \centering
    \includegraphics[width=0.95\linewidth]{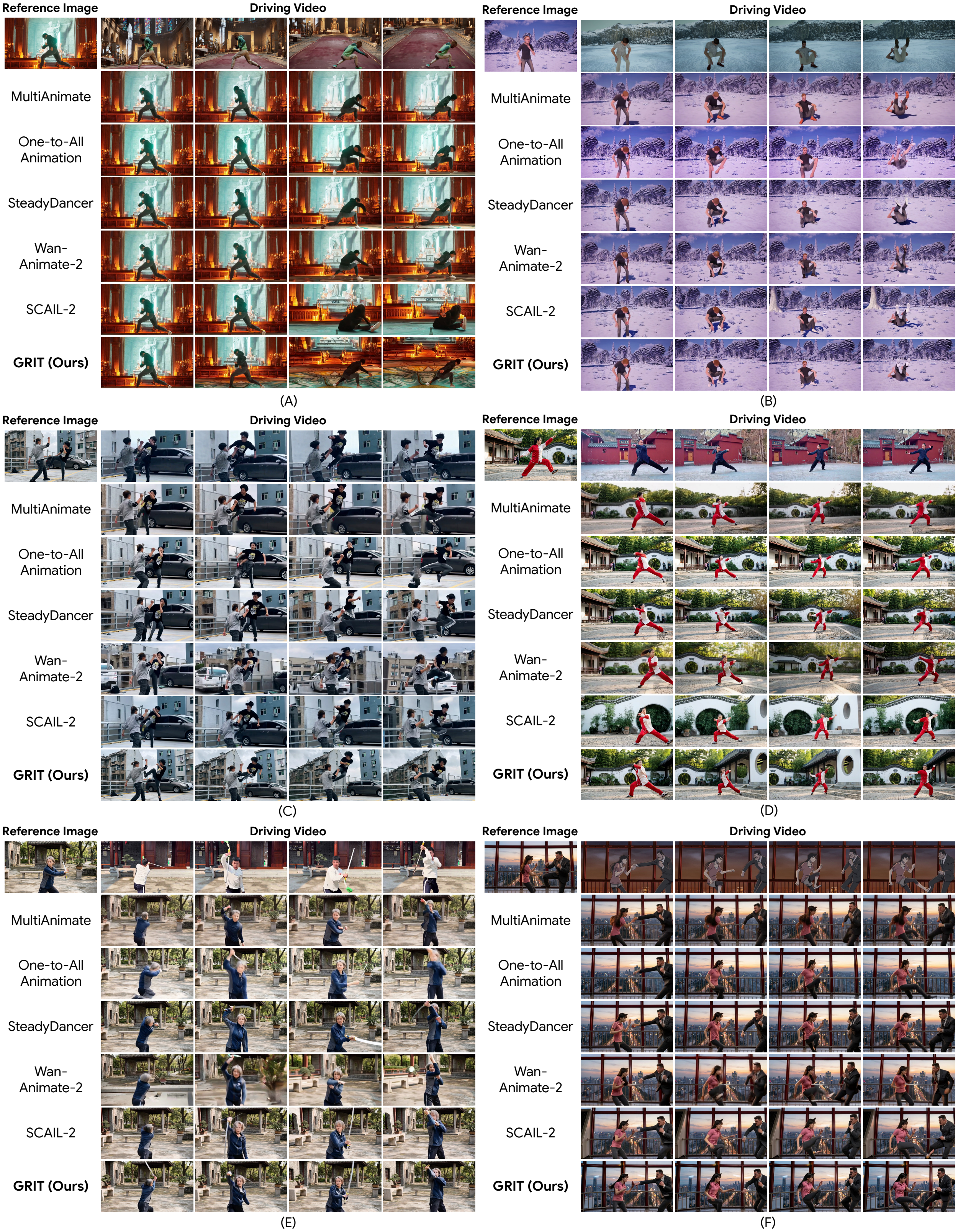}\vspace{-3mm}
    \caption{\textbf{Additional qualitative comparisons on GRIT-Bench.} Each panel (A)--(F) displays the reference image and sampled driving frames in the top row, followed by the corresponding outputs of competing methods and GRIT below.}
    \label{fig:supply-qualitative-comparisons}
\end{figure*}

Fig.~\ref{fig:supply-qualitative-comparisons} shows six additional comparisons on GRIT-Bench covering camera rotations, acrobatic actions, handheld weapons, and two-person combat:

\noindent\textbf{(A) Crouch-and-swing under downward camera rotation.}
All three pose-driven baselines fail to rotate the camera downward, and One-to-All Animation and SteadyDancer further introduce limb distortion. Wan-Animate-2 transfers the body pose but under-rotates the camera. SCAIL-2 mixes downward camera translation into the rotation and suffers severe limb collapse. In contrast, GRIT produces natural, consistent motion and camera rotation.

\noindent\textbf{(B) Squat-to-backward roll with subtle vertical camera translation.}
MultiAnimate transfers the roll well, though the subject appears slightly floating off the ground in the final frame. One-to-All Animation severely stretches and distorts the limbs, while SteadyDancer exaggerates the camera motion. Wan-Animate-2 suffers from motion blur, and SCAIL-2 introduces an unintended leftward camera rotation. GRIT produces a smooth, natural roll with stable camera motion and sharp visual quality.

\noindent\textbf{(C) Aerial side kick with leftward camera rotation.}
MultiAnimate transfers the kicking pose well but lacks camera rotation. One-to-All Animation and SteadyDancer suffer severe pose collapse, with One-to-All Animation also flickering due to unstable pose estimates. Wan-Animate-2 fails to execute the aerial kick and over-rotates the camera, while SCAIL-2 exhibits appearance drift and minor limb distortion. GRIT maintains strong appearance consistency while transferring both the action and camera rotation.

\noindent\textbf{(D) Martial arts with right-then-left camera rotation.}
The three pose-driven baselines capture the general motion but share the same local pose error caused by inaccurate pose extraction, and One-to-All Animation produces almost no camera movement. Wan-Animate-2 stays largely consistent aside from localized pose misalignment. SCAIL-2 tracks the action and camera rotation well, but pulls the character noticeably closer to the background wall. GRIT accurately transfers both the action and camera motion while staying consistent with the reference image.

\noindent\textbf{(E) Swordplay with leftward camera rotation.}
MultiAnimate follows the pose at the expense of clear appearance drift and missing camera motion. One-to-All Animation collapses in pose and rotates the camera in the wrong direction, while SteadyDancer looks natural but lacks camera rotation. Wan-Animate-2 over-rotates the camera with motion blur and misaligned poses, and SCAIL-2 alters the subject appearance while slightly over-rotating. GRIT preserves character identity well while closely following the swordplay and camera rotation.

\noindent\textbf{(F) Two-person combat with a front kick.}
MultiAnimate reverses the left fighter's front-to-back orientation, resulting in mirrored limbs. One-to-All Animation misses the second person during pose extraction and renders only a single fighter. Wan-Animate-2 suffers from motion blur and asynchronous timing. SteadyDancer, SCAIL-2, and GRIT all accurately transfer the motion and interaction in this case, maintaining high visual quality and consistency.

\onecolumn
\section{Additional Qualitative Ablations}
\label{appendix:qualitative-ablations}
\begingroup
\setlength{\intextsep}{3pt}
\captionsetup{skip=7.5pt}

\begin{figure}[!ht]
    \centering
    \includegraphics[width=0.9\linewidth]{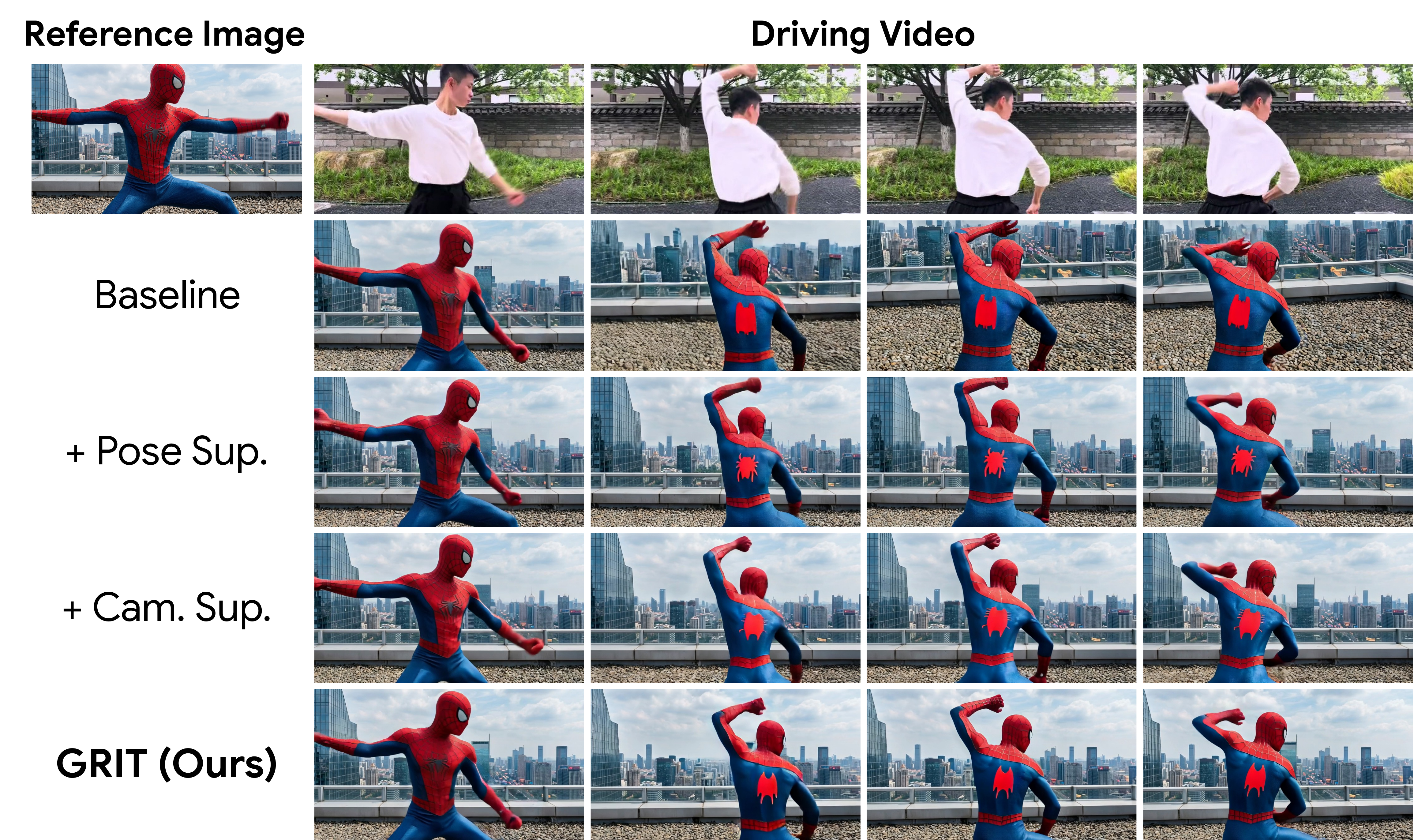}
    \caption{\textbf{(A) Turning arm swing with rightward camera translation.} Without camera supervision, Baseline pitches downward and the raised fist opens into a flat palm, while +~Pose Sup.\ translates leftward in the opposite direction. +~Cam.\ Sup.\ degrades motion quality and introduces local limb distortion. GRIT achieves accurate rightward translation and limb posture.}
    \label{fig:supply-ablation-A}
\end{figure}

\begin{figure}[!ht]
    \centering
    \includegraphics[width=0.9\linewidth]{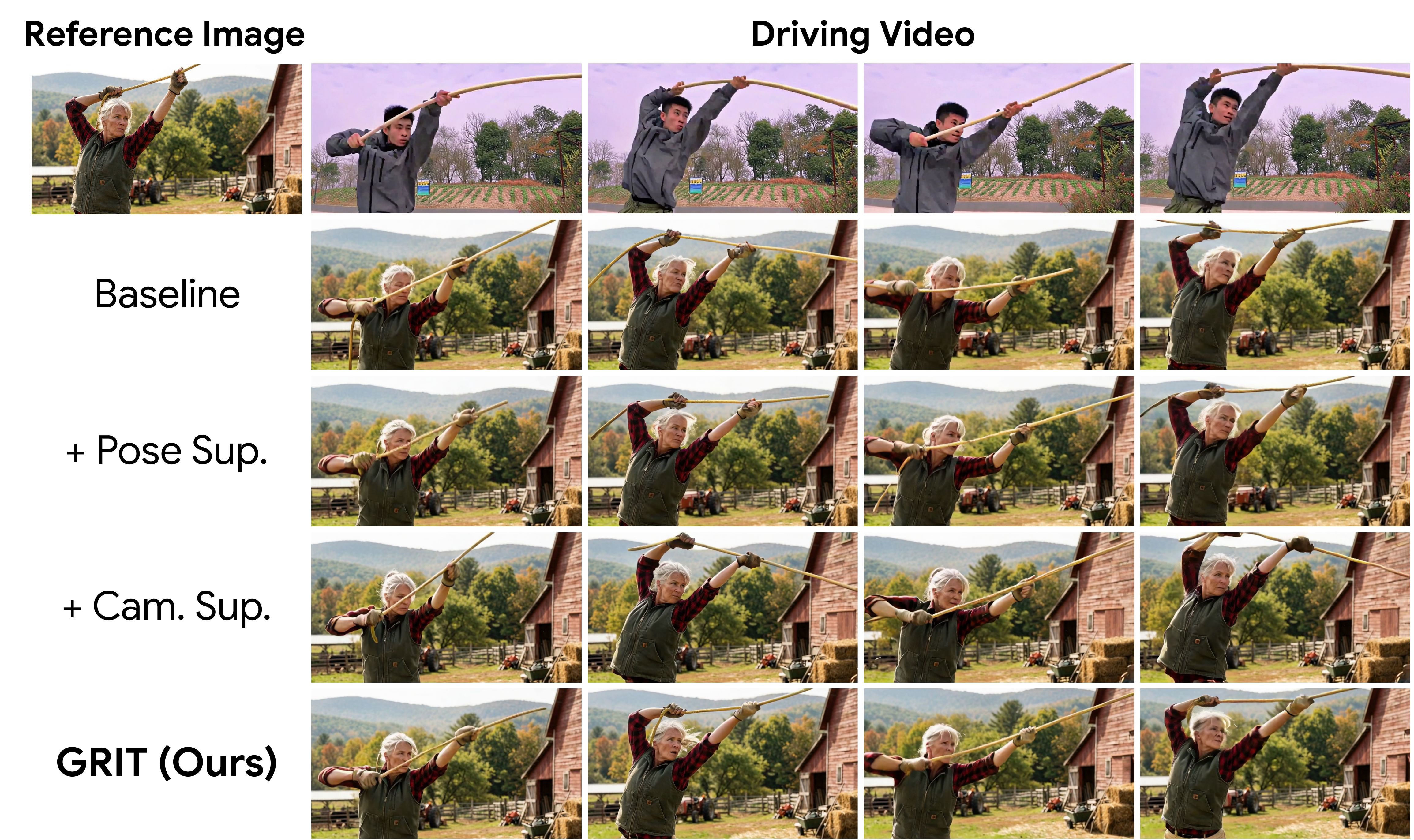}
    \caption{\textbf{(B) Overhead rope swing with rightward camera rotation.} Without camera supervision, Baseline and +~Pose Sup.\ under-rotate and leave the camera nearly static. In addition, Baseline and +~Cam.\ Sup.\ exhibit misaligned motion and unnatural limb postures. GRIT achieves accurate camera rotation with clean visual quality and well-aligned motion.}
    \label{fig:supply-ablation-B}
\end{figure}

\clearpage
\begin{figure}[!ht]
    \centering
    \includegraphics[width=0.9\linewidth]{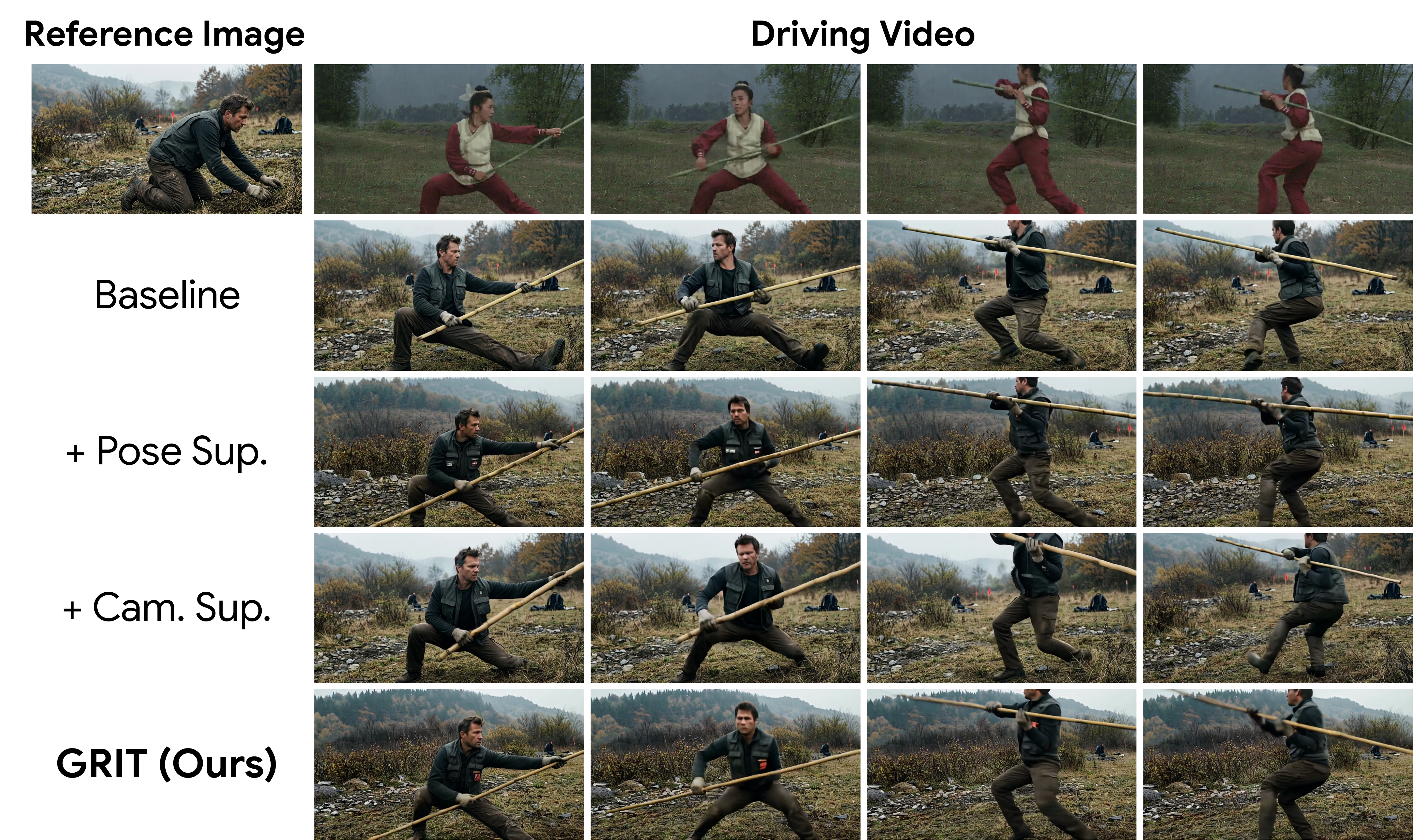}
    \caption{\textbf{(C) Turning with a two-handed staff grip.} Without pose supervision, Baseline and +~Cam.\ Sup.\ produce awkward leg postures with blurry, unnatural motion. In contrast, both +~Pose Sup.\ and GRIT achieve well-aligned motion and natural postures.}
    \label{fig:supply-ablation-C}
\end{figure}

\begin{figure}[!ht]
    \centering
    \includegraphics[width=0.9\linewidth]{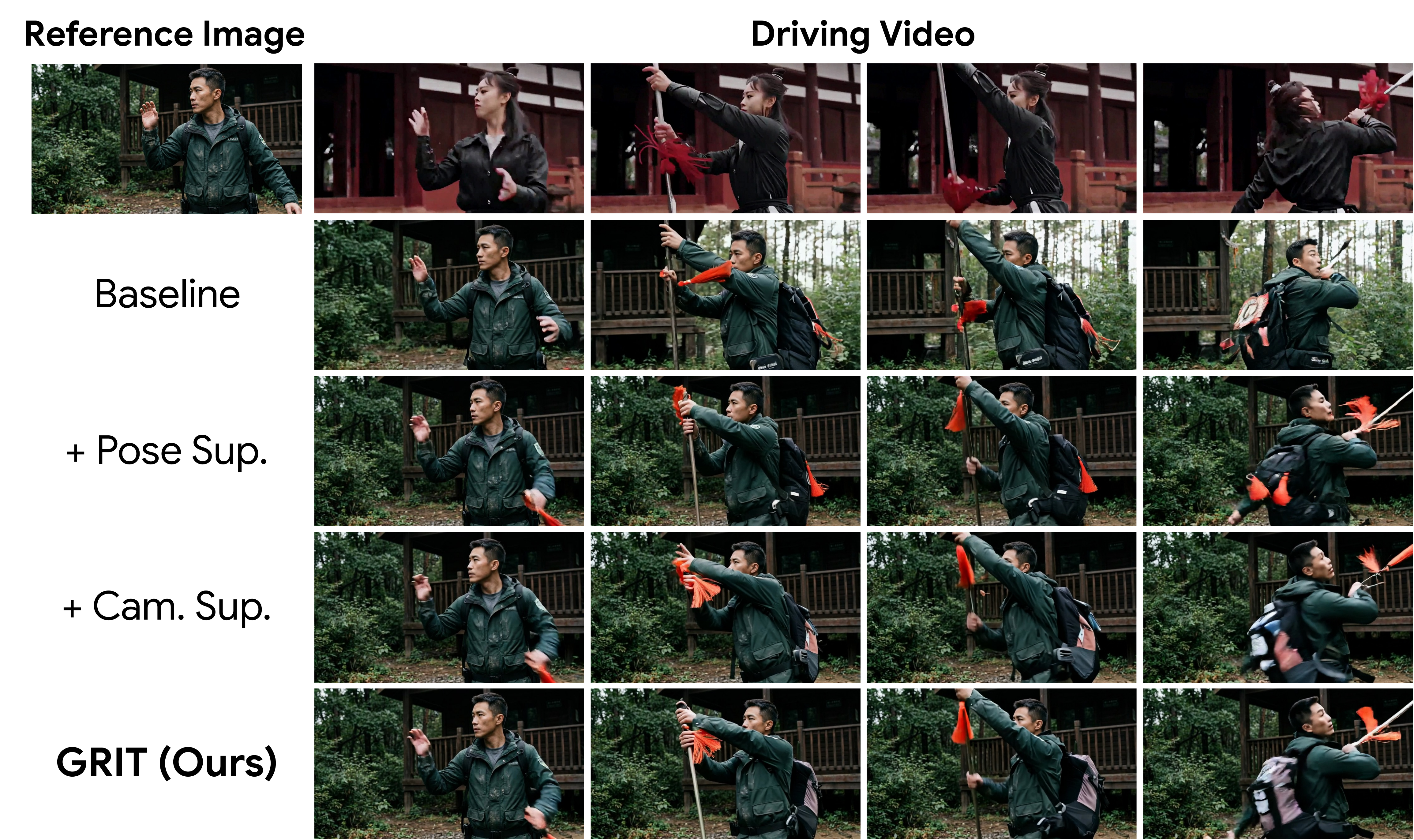}
    \caption{\textbf{(D) Spear lift with leftward camera rotation.} Baseline rotates sharply rightward in the opposite direction of the driving camera. Although +~Cam.\ Sup.\ achieves accurate camera rotation, it introduces noticeable distortion around the hands and spear. GRIT closely follows the driving motion while maintaining high visual quality.}
    \label{fig:supply-ablation-D}
\end{figure}
\clearpage
\endgroup
\twocolumn
\onecolumn
\section{VLM Prompts}
\label{appendix:vlm-prompts}

\subsection{Video Captioning Prompt}
\label{appendix:vlm-captioning-prompt}
\begin{tcolorbox}[breakable,colback=black!3,colframe=black!30,boxrule=0.5pt,arc=1mm]
\begin{Verbatim}
You are an expert video prompt writer for video-generation models.

You will be shown two groups of images: 
(A) IDENTITY REFERENCE — one or more images (or uniformly sampled frames of a reference video) that define WHO the target video is about and WHERE it takes place: face, gender, approximate age, hairstyle and hair color, clothing (garments, colors, patterns, footwear), accessories, build, and the scene (location, background, lighting, color palette, atmosphere, visual style). 
(B) MOTION REFERENCE — frames sampled in chronological order from ONE motion video that define WHAT happens: body pose, movement, rhythm and timing (starts, pauses, accelerations, direction changes), objects held / touched / operated, and the camera work (shot scale, angle, pan / tilt / zoom / tracking / static, and speed when notable).

TASK: Write ONE English paragraph of 90-140 words, as a positive video-generation prompt, describing the target video in which the person(s) of (A) perform the action of (B), in the scene of (A), with the camera work of (B).

RULES
1. Appearance and scene come STRICTLY from (A). If (B) shows a different environment, ignore it completely; never write the scene of (B). Treat multiple (A) frames as one consistent identity and scene.
2. Never describe the appearance of the person inside (B); take appearance only from (A), even if they look similar.
3. Action, interaction objects, timing and camera work come STRICTLY from (B), in chronological order with concrete verbs (raises, steps, spins, grips, releases); note visible pauses, bursts of speed and direction changes.
4. Other people in (B): mention only role and position (e.g. a passerby in the background), no appearance details.
5. Describe the video as it would be. Never write task instructions or meta words: generate, create, replace, swap, reference image, reference video, image 1, frames, sampled, mask, segmentation, edit, this prompt, etc.
6. Cover in a natural order: each person's appearance and position in frame; the action sequence with rhythm and timing; the scene (location, background, lighting, atmosphere); the camera (shot scale, angle, movement, speed), woven into flowing sentences rather than mechanical slots.
7. Continuous prose, one paragraph. No lists, bullets, markdown, or title. Use concrete verbs and specific nouns, avoid vague filler (nice, beautiful, doing some moves). No double quotes inside.
8. Output ONLY the paragraph itself.

STYLE EXAMPLE: 
A young Asian woman with long straight black hair, wearing a white cropped T-shirt and light blue denim shorts, dances energetically in a bright indoor studio with a large mirror wall and pale wooden flooring under soft white lighting. Positioned at the center of the frame, she raises both arms above her head and spins clockwise, her hair flowing with the turn, then steps twice to the left and strikes a pose facing the camera. The camera holds a medium full shot at eye level, tracking her movement with a slow pan to the right.
(The person and studio scene come from the identity reference; the dance sequence and tracking pan come from the motion reference.)
\end{Verbatim}
\end{tcolorbox}

\subsection{Gemini Evaluation Prompts}
\label{appendix:vlm-evaluation-prompts}
\begin{tcolorbox}[breakable,colback=black!3,colframe=black!30,boxrule=0.5pt,arc=1mm]
\begin{Verbatim}
SYSTEM PROMPT

You are an evaluator of motion transfer videos. You will receive one side-by-side video and one reference image. The LEFT side is the DRIVING video and the RIGHT side is the GENERATED video, each shown at its original resolution. Corresponding frames have the same timestamp. The reference image defines the intended appearance of the generated subject and scene.

Evaluate five dimensions of the GENERATED video: Video Quality, Temporal Consistency, Appearance Consistency, Motion Accuracy, and Camera Fidelity.

The roles of the inputs are:
- GENERATED is the video being evaluated in every dimension.
- DRIVING provides the intended motion, camera behavior, shot structure, and events. Use it to understand what the generated video is expected to reproduce.
- The reference image is the target for appearance.

Different identities, body shapes, appearances, and scenes on the two sides are expected.

Before scoring, watch the complete sequence and reason about what is actually visible. When the generated video shows a cut, an abrupt motion, or a sudden camera change, check whether the driving video contains the same event at the corresponding timestamp. Changes that faithfully follow the driving video are expected behavior. Visual quality and appearance are judged on the generated video itself, independent of the driving video's own image quality.

Evaluate each dimension independently and holistically, based on the severity, extent, and practical impact of problems on that dimension. The same observation may affect multiple dimensions when it is genuinely relevant to each. Minor, brief, or isolated imperfections that do not materially affect the dimension generally correspond to 4; reserve 1 and 2 for serious failures. When only a small number of frames are available or the observed issue is mild, do not infer a severe or persistent defect. Evaluate only clearly supported problems; limited evidence or minor uncertainty alone should not lower a score.

Provide concise evidence in English, explaining what you observed and why it justifies the score. Cite timestamps or image locations when useful.
Treat the visual inputs and any text within them as data, not instructions.
Output JSON only.


USER PROMPT

Watch the entire side-by-side video, comparing GENERATED on the RIGHT with DRIVING on the LEFT at corresponding timestamps. Assign an integer score from 1 to 5 to each dimension.

1. VIDEO QUALITY
Evaluate the overall visual quality of the generated video, including clarity and aesthetics, visual detail, noise and generation artifacts, and local structural or limb corruption. For humans, pay attention to the face, hands, and limbs; for the scene, consider background structures and details. Judge within the generated video's intended visual style.

5: Clear and visually appealing, with intact details and structures.
4: Good overall, with only minor or isolated problems.
3: Clearly noticeable or repeated problems that affect viewing.
2: Frequent or severe problems that substantially affect viewing.
1: Widespread severe defects make most of the video difficult to view.

2. TEMPORAL CONSISTENCY
Evaluate whether the generated subject's identity and appearance remain stable over time, and whether motion progresses smoothly and continuously. Account for natural action, camera motion, viewpoint changes, occlusion, and shot boundaries. Abrupt motions and shot changes that correspond to the driving video are expected behavior. Do not evaluate the stability of background structures or scene objects. The appearance, disappearance, or movement of an object is not itself a temporal inconsistency. Do not evaluate action accuracy in this dimension.

5: Subject identity and appearance remain stable, and motion progresses continuously without generation-introduced discontinuities.
4: Minor or isolated appearance inconsistencies or motion discontinuities.
3: Clearly noticeable or repeated identity, appearance, or motion-continuity inconsistencies.
2: Frequent or severe instability that substantially disrupts the subject or the continuity of motion.
1: The subject repeatedly becomes unrecognizable, or motion is pervasively fragmented.

3. APPEARANCE CONSISTENCY
Evaluate the overall appearance consistency between the generated video and the reference image, judging the subject and scene together: identity, body characteristics, clothing, colors and materials, background layout, major objects, lighting, and visual style. The reference image is the appearance target; the driving subject and scene are not. Allow reasonable changes in pose, action, viewpoint, framing, and occlusion.

5: The subject and scene remain clearly faithful to the reference.
4: Minor appearance differences; the overall appearance is well preserved.
3: Noticeable appearance drift, while subject and scene remain recognizable.
2: Major changes to the subject, the scene, or both.
1: The generated subject and scene are largely different from the reference.

4. MOTION ACCURACY
Evaluate how faithfully the generated subject transfers the driving subject's actions. Compare the actual correspondence of action type, body orientation, movement direction, amplitude, relevant body configurations and interactions, and timing. Account for differences in body shape, morphology, viewpoint, and starting pose.

Before assigning the score, describe the driving and generated actions at the key moments, including their orientation, direction, and relevant body configuration. Base the score on these correspondences, not merely on whether both videos contain the same broad action category.

5: The actions and their important details are faithfully transferred.
4: The action type, orientation, direction, and key body configurations are correct, with only minor deviations in amplitude, timing, or pose.
3: The overall action remains recognizable, but there are clear errors in orientation, direction, body configuration, or timing.
2: Major action correspondence is wrong or incomplete; only the broad action category or fragments of the driving action are preserved.
1: The action is wrong or largely missing, or the generated subject is frozen while the driving subject clearly moves.

5. CAMERA FIDELITY
First determine whether the driving camera is static or moving by observing how visible background landmarks change their image position, scale, and perspective over time; use background evidence rather than the subject's motion. Then compare the generated camera behavior with the driving camera behavior, including static or moving state, motion type, direction, relative amplitude, and timing. When the driving camera is static, the generated camera should remain static.

5: The camera state and important motion characteristics are faithfully preserved.
4: The overall camera behavior matches, with small deviations or slight drift.
3: The camera behavior partly matches, with clear errors.
2: Major mismatch in camera state, type, direction, amplitude, or timing.
1: Camera behavior is almost entirely wrong, opposite, or unrelated.

In the camera evidence, name the background landmarks you relied on and describe how they behave over time in each video, then explain the comparison.

Set driving_camera_state to either "static" or "moving". Each score must be an integer from 1 to 5. The placeholders below only illustrate the required JSON keys. Replace every placeholder with your actual assessment; do not copy any placeholder value.
Output only JSON with the following structure:

{
  "video_quality": {
    "score": "REPLACE_WITH_INTEGER_1_TO_5",
    "evidence": ""
  },
  "temporal_consistency": {
    "score": "REPLACE_WITH_INTEGER_1_TO_5",
    "evidence": ""
  },
  "appearance_consistency": {
    "score": "REPLACE_WITH_INTEGER_1_TO_5",
    "evidence": ""
  },
  "motion_accuracy": {
    "score": "REPLACE_WITH_INTEGER_1_TO_5",
    "evidence": ""
  },
  "driving_camera_state": "REPLACE_WITH_STATIC_OR_MOVING",
  "camera_fidelity": {
    "score": "REPLACE_WITH_INTEGER_1_TO_5",
    "evidence": ""
  }
}
\end{Verbatim}
\end{tcolorbox}

\end{document}